\documentclass{article}

\usepackage{microtype}
\usepackage{graphicx}
\usepackage{subcaption}
\usepackage{booktabs} 

\PassOptionsToPackage{hyphens}{url}
\usepackage{hyperref}

\usepackage[preprint]{icml2027}
\hypersetup{pdfsubject={}}

\usepackage{amsmath}
\usepackage{amssymb}
\usepackage{mathtools}
\usepackage{amsthm}
\usepackage{array}

\usepackage[capitalize,noabbrev]{cleveref}

\theoremstyle{plain}

\theoremstyle{definition}

\theoremstyle{remark}

\newcommand{\cmean}{\overline{\hat{c}}}
\newcommand{\xhat}{\hat{x}_{0,s}}
\newcommand{\ehat}{\hat{e}}

\icmltitlerunning{SpecAhead: Lookahead Scheduling and Speculative Decoding for Fast Autoregressive Video Diffusion}

\begin{document}

\twocolumn[
  \icmltitle{SpecAhead: Lookahead Scheduling and Speculative Decoding\texorpdfstring{\\}{}
    for Fast Autoregressive Video Diffusion}


  \icmlsetsymbol{lead}{\dag}

  \begin{icmlauthorlist}
    \icmlauthor{Ruiqiang Zhang}{xiaomi,ustc}
    \icmlauthor{Zhenxin Zhu}{xiaomi}
    \icmlauthor{Zhijian Huang}{xiaomi}
    \icmlauthor{Xiuyuan Ma}{xiaomi}
    \icmlauthor{Bing Wang}{xiaomi,lead}
    \icmlauthor{Guang Chen}{xiaomi}
    \icmlauthor{Hangjun Ye}{xiaomi}
    \icmlauthor{Zehua Ma}{ustc}
    \icmlauthor{Weiming Zhang}{ustc}
  \end{icmlauthorlist}

  \icmlaffiliation{xiaomi}{Xiaomi EV}
  \icmlaffiliation{ustc}{Anhui Province Key Laboratory of Digital Security}

  \icmlcorrespondingauthor{Zehua Ma}{mzh045@ustc.edu.cn}
  \icmlcorrespondingauthor{Weiming Zhang}{zhangwm@ustc.edu.cn}

  \icmlkeywords{autoregressive video diffusion, speculative decoding, world models, efficient inference, video generation}

  \vskip 0.25in

  \begin{center}
    \captionsetup{hypcap=false}
    {\includegraphics[width=\textwidth]{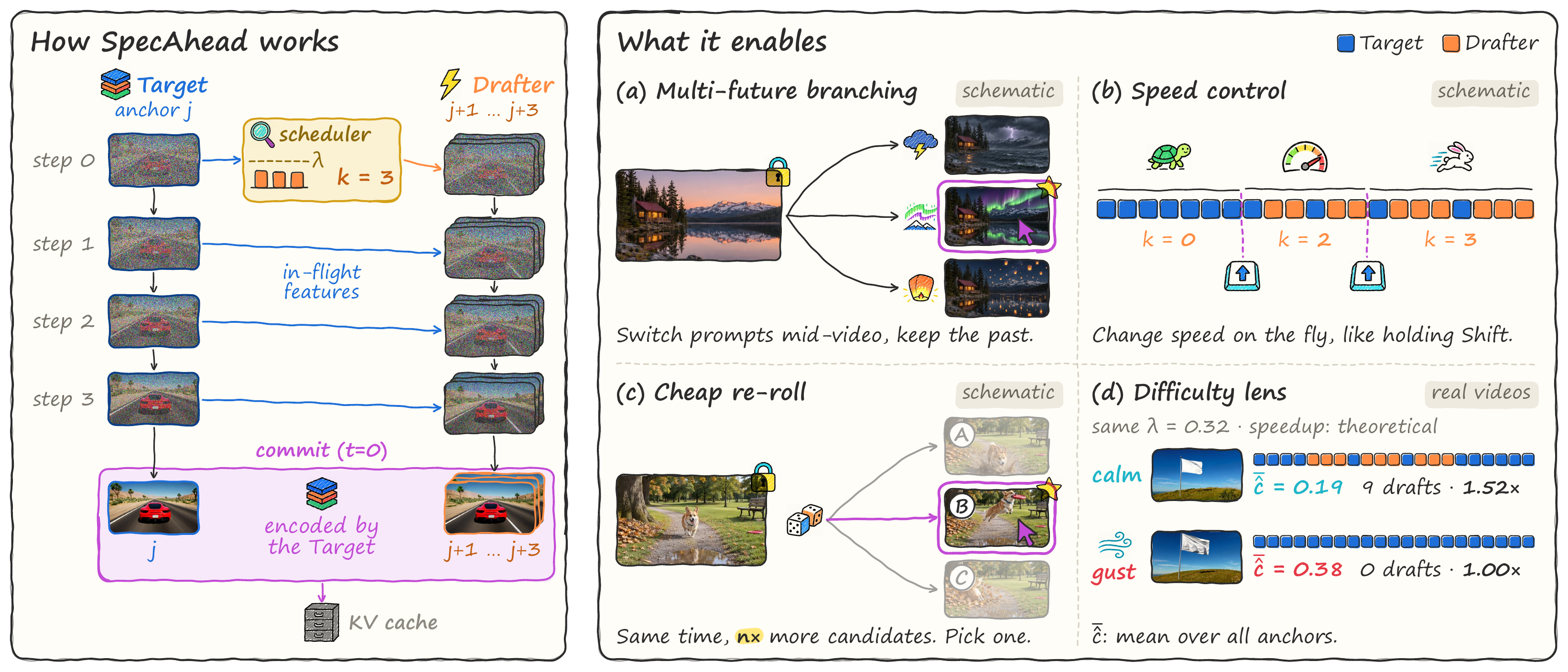}}
    \captionof{figure}{SpecAhead. Left: after an anchor's first denoising step, the scheduler sets how many next frames the small Drafter drafts; the Drafter denoises them in lockstep with the anchor from the frozen Target's in-flight features, and the Target commits every frame. Right: (a)~switch prompts, keep the past; (b)~change speed on the fly (steady state $1.00\times$, $2.14\times$, $2.50\times$ for $k=0,2,3$); (c)~more candidates in the same time; (d)~at $\lambda=0.32$, the calm and gusty flag videos have mean predicted difficulties of 0.19 and 0.38, with 9 drafts ($1.52\times$) and none, respectively. (a)--(c) are schematic, (d) shows actual outputs; speedups are theoretical, from Target forward counts.}
    \label{fig:teaser}
  \end{center}
  \vskip 0.1in
]


\printAffiliationsAndNotice{\textsuperscript{\dag}Project leader. }

\begin{abstract}
Autoregressive video diffusion models, the basis of interactive world models and streaming generation, generate a video frame by frame with a KV cache; even a four-step large model runs four denoising passes and a commit pass per frame. We present SpecAhead, in which a small Drafter drafts upcoming frames while a frozen large Target writes all the memory. After an anchor frame's first denoising step, Lookahead Scheduling predicts the drafting error of the next frames from the current anchor's difficulty estimate and a position prior and chooses how many to draft under a budget $\lambda$. Lockstep Speculative Decoding denoises the drafts at the anchor's noise level from the Target's in-flight features and clean estimate, has the Target commit every drafted frame, and trains the Drafter by lockstep trajectory distillation. With a 14B few-step Target and a 1.3B Drafter, SpecAhead speeds up the generation loop by a measured $1.73\times$ when 51\% of the latent frames are drafted, is orthogonal to step distillation, and spans Target-only generation to the densest route with one $\lambda$. On a VBench subset, SpecAhead maintains broadly comparable performance to Target-only generation across evaluated dimensions, with aesthetic, imaging, and consistency-related scores within 0.88 points.
\end{abstract}

\section{Introduction}
\label{sec:intro}

Autoregressive video diffusion generates a video frame by frame, keeps the past in a KV cache, and can take new conditions while it generates \citep{diffusionforcing,causvid,selfforcing,causalforcing}. This makes it the engine of interactive world models \citep{genie3,matrixgame2,lingbotworld2}, of streaming generation with per-frame deadlines and prompt switches \citep{streamdiffusionv2,longlive,alayaworld}, and of driving and robotics simulators that need many rollouts \citep{omnidreams,horizondrive,ctrlworld,worldgym}.

Larger models produce better videos but run more slowly: in the same measurement by \citet{bigsmall}, the 14B Krea Realtime \citep{krearealtime} generates 3.3 frames per second and the 1.3B Self Forcing \citep{selfforcing} 17.1. Step distillation has reduced denoising to four steps per frame and recently to two \citep{dmd,dmd2,consistency,causalforcingpp,longlive2}, but the large model still runs on every frame: in our setting, four denoising passes and one commit pass of the 14B model, and frame $j{+}1$ waits until frame $j$ is committed. We ask how to use the large model only where it is needed while the world state in the KV cache is still written by the large model alone.

Recent methods pair a small model with a large one \citep{sdvg,draftforcing,prospectiveforcing,bigsmall,collabforcing}, and three questions separate them from ours. \emph{When does drafting start?} Methods that condition on committed history wait until the anchor is committed, so drafting and anchor denoising run one after the other. \emph{How many frames are drafted?} SDVG, Draft Forcing and Prospective Forcing judge each draft after producing it, BigSmall allocates by detected content change, and Collaborative Forcing by the effective rank of Draft features. \emph{Who writes the memory?} In SDVG the draft model updates its history with its own outputs, which makes the context of later frames differ from the emitted video, as Collaborative Forcing points out \citep{collabforcing}; Collaborative Forcing and BigSmall also keep caches of the small model's own outputs. For a world model the KV cache is the world state, so this affects the consistency of long rollouts.

SpecAhead rests on three observations. First, the Target's features at each anchor inform drafting decisions. Mean predictions across anchors rank 35 probe videos by measured difficulty (Spearman 0.955), and difficulty-guided routing outperforms fixed routing at matched budgets on 160 VBench videos (\cref{sec:difficulty}). Second, while denoising the anchor, the Target already computes what the next frames need, its multi-layer features and clean estimate, so a Drafter step can run in lockstep with the anchor and alongside the next Target step. Third, labels from Target-only rollouts or ground-truth videos give one Drafter input many targets, and L2 regression averages them into blurred drafts; labels must follow the information structure of lockstep inference.

\Cref{fig:teaser} summarizes SpecAhead: under one budget $\lambda$, harder prompts draft fewer frames, and raising $\lambda$ increases the fraction of drafted frames from Target-only generation toward the densest route. Upcoming conditions can be drafted while they remain fixed over a group, with $k=0$ when they change. SpecAhead keeps the few-step Target frozen, so it is orthogonal to step distillation. Our contributions are:
\begin{itemize}
\item \textbf{Lookahead Scheduling} (first observation): predict, then draft.\footnote{Here, lookahead means deciding before drafting how many future frames to draft; it is unrelated to Lookahead Decoding for language models \citep{lookaheaddecoding}.} After step 0 of each candidate anchor, a 5.3M-parameter MLP updates the difficulty estimate. A position prior scales it for each future frame, and $\lambda$ controls how many frames to draft (\cref{sec:scheduling,sec:difficulty}).
\item \textbf{Lockstep Speculative Decoding} (second and third): the Drafter denoises the drafts in lockstep with the anchor from the Target's in-flight features and clean estimate, and the Target commits every drafted frame, so the KV cache is written by the large model alone. The Drafter is trained by lockstep trajectory distillation, on labels that the Target generates under the lockstep information structure (\cref{sec:costs,sec:lockstep,sec:distill}).
\item \textbf{Evidence}: on a frozen few-step Target, we measure speed and quality across $\lambda$ and analyze ablations, difficulty and scheduling (\cref{sec:experiments}).
\end{itemize}

\begin{figure*}[t]
  \centering
  \includegraphics[width=\textwidth]{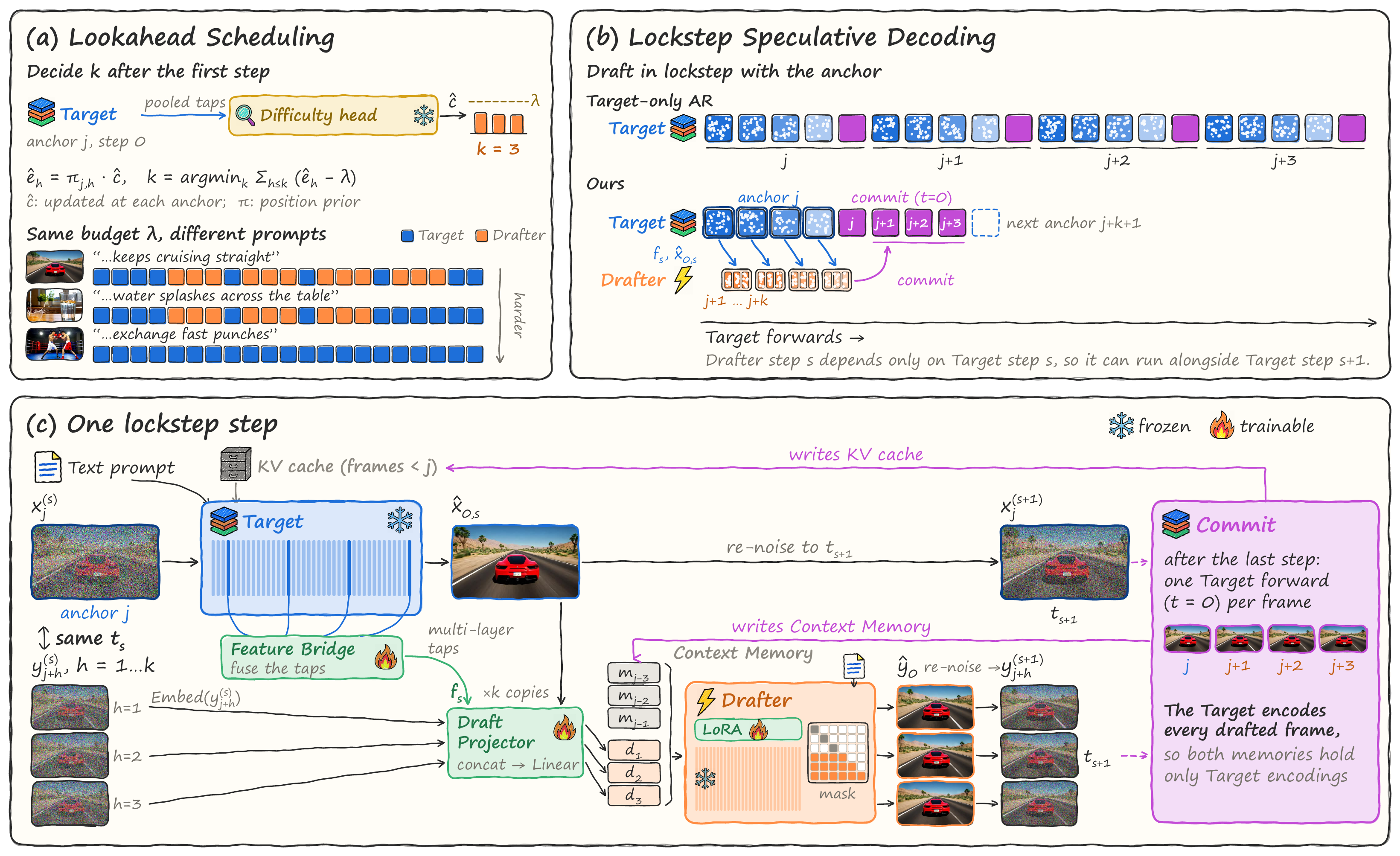}
  \caption{Inference of SpecAhead. (a)~Lookahead Scheduling: after the Target's first step on a candidate anchor $j$, the head predicts $\hat{c}_{v,j}$ anew and scales it by the position prior to obtain $\hat{e}_{j,h}=\pi_{j,h}\hat{c}_{v,j}$, and the anchor drafts $k=\arg\min_k\sum_{h\le k}(\hat{e}_h-\lambda)$ frames; bottom: routes of three prompts under one $\lambda$. (b)~Lockstep Speculative Decoding: the $k$ drafts are denoised in lockstep with the anchor, and Drafter step $s$ depends only on Target step $s$. (c)~One lockstep step ($k=3$): the Drafter reads fused multi-layer Target features, the anchor's clean estimate and committed context; one Target forward commits each drafted frame.}
  \label{fig:method}
\end{figure*}

\section{Related Work}
\label{sec:related}

\paragraph{Autoregressive video diffusion.} Causal video diffusion models are trained with independent per-token noise levels \citep{diffusionforcing}, distilled from a bidirectional teacher into few steps \citep{causvid}, trained on their own rollouts \citep{selfforcing}, or initialized by ODE distillation from an autoregressive teacher before DMD \citep{causalforcing}; Causal Forcing++ reaches one or two steps per frame \citep{causalforcingpp}, and later work extends generation to minutes (\cref{app:related}). These methods improve one model or reduce its steps per frame; SpecAhead distributes frames between two existing models after distillation, so the two speedups multiply (\cref{sec:costs}).

\paragraph{Accelerating video diffusion inference.} Within one model, Speculative Forcing stops denoising converged tokens early \citep{specforcing}, selective computation, sparse attention and caching skip redundant work \citep{scope,dasa,ctrlcache}, FlashForward pipelines denoising stages with in-flight KV \citep{flashforward}, and Surprise Forcing, DSA and DISK set the number of denoising steps by content \citep{surpriseforcing,dsa,disk}. SpecAhead instead hands whole frames to a small model; like Surprise Forcing, it decides after the first denoising step, but from a learned estimate at the current anchor rather than a heuristic distance between adjacent frames.

\paragraph{Speculative decoding.} In language models, a small model drafts tokens and the target verifies them in parallel \citep{leviathan2023,chen2023}, with drafts from the target's features or extra heads and adaptive draft lengths \citep{eagle,medusa,adaflash}; in video, SDVG and Prospective Forcing draft blocks and then verify them, as does the concurrent Draft Forcing \citep{sdvg,prospectiveforcing,draftforcing}. Speculative decoding accepts or rejects a drafted token by the target model's probability of it, but a few-step video diffusion model does not give the probability of a frame, so this rule does not carry over to video frames. SpecAhead therefore decides how many frames to draft before drafting (\cref{sec:scheduling}), and the Target commits every drafted frame (\cref{sec:lockstep}).

\paragraph{Future prediction and large--small collaboration.} Next Forcing and Prospective Forcing train the main model with modules that predict future chunks or frames, and Video-Mirai aligns causal features with future features of a bidirectional model \citep{nextforcing,prospectiveforcing,foresight}; SpecAhead keeps the Target frozen. SRDiffusion and TRACK split denoising steps between a large and a small model \citep{srdiffusion,track}, and BigSmall and, concurrently, Collaborative Forcing assign chunks to the two models \citep{bigsmall,collabforcing}.

\section{Preliminaries}
\label{sec:prelim}

\subsection{Frame-Wise Causal Video Diffusion and Commits}
\label{sec:causal}

A video latent has $N=21$ frames, which the VAE decodes to 81 RGB frames at $832\times480$ and 16\,fps; \emph{frame} always means latent frame. The Target generates frames in temporal order and denoises each in $S=4$ steps with noise levels $\sigma_s\in\{1.0, 0.9375, 0.8333, 0.625\}$. In the rectified-flow parametrization $x=(1-\sigma)x_0+\sigma\epsilon$ \citep{rectifiedflow,flowmatching}, the model predicts the velocity $v_\theta\approx\epsilon-x_0$, so step $s$ yields the clean estimate
\begin{equation}
\hat{x}_{0,s}=x^{(s)}-\sigma_s\,v_\theta\bigl(x^{(s)},t_s\bigr),
\label{eq:x0}
\end{equation}
which is re-noised with fresh noise to $\sigma_{s+1}$; the last step outputs $\hat{x}_{0,s}$. \emph{Committing} a frame runs one more forward on its clean latent at $t=0$ and writes its keys and values into the KV cache, through which later frames see the past. Target-only generation thus costs $S{+}1=5$ Target forwards per frame and 105 per video, and step 0 of frame $i{+}1$ waits until frame $i$ is committed.

\subsection{Draft Groups, Cost and Speedup}
\label{sec:costs}

\paragraph{Routing.} The Target generates frames 0--2 to fill the Drafter's context window of $W=3$ frames. At a candidate anchor $j$ ($3\le j\le17$), a group size $k\in\{0,1,2,3\}$ is chosen: the Target generates the anchor, the Drafter generates frames $j{+}1,\dots,j{+}k$, and the next candidate anchor is $j{+}k{+}1$. The remaining frames come from the Target, and every frame is committed to the Target's KV cache in temporal order. When every anchor drafts $k=3$, the route is \texttt{MMMMDDDMDDDMDDDMDDDMM} (M: Target, D: Drafter), the \emph{densest route}, so the fraction $\rho$ of drafted latent frames is at most $12/21=57.1\%$.

\paragraph{Cost and speedup.} A draft group costs $5{+}k$ Target forwards (four denoising steps and a commit for the anchor, and a commit per drafted frame) instead of $5(k{+}1)$, plus four Drafter forwards. Drafter step $s$ depends only on Target step $s$, Drafter step $s{-}1$ and committed frames, and only the commits of drafted frames wait for the Drafter, so Drafter step $s$ can run alongside Target step $s{+}1$. If it is fully overlapped and all forwards take the same time, a steady stream of groups with $k$ drafted frames gives a speedup of
\begin{equation}
\frac{(S+1)(k+1)}{S+1+k},
\label{eq:steady}
\end{equation}
which at $S=4$ is $2.14\times$ for $k=2$ and $2.5\times$ for $k=3$. For a 21-frame video, the densest route gives $105/57=1.84\times$ by forward counts and $1.895\times$ by FLOPs, because the attention cost grows with the frame position. With step distillation, the two speedups multiply (\cref{app:cost}).

\section{Method}
\label{sec:method}

\begin{figure*}[t]
  \centering
  \includegraphics[width=\textwidth]{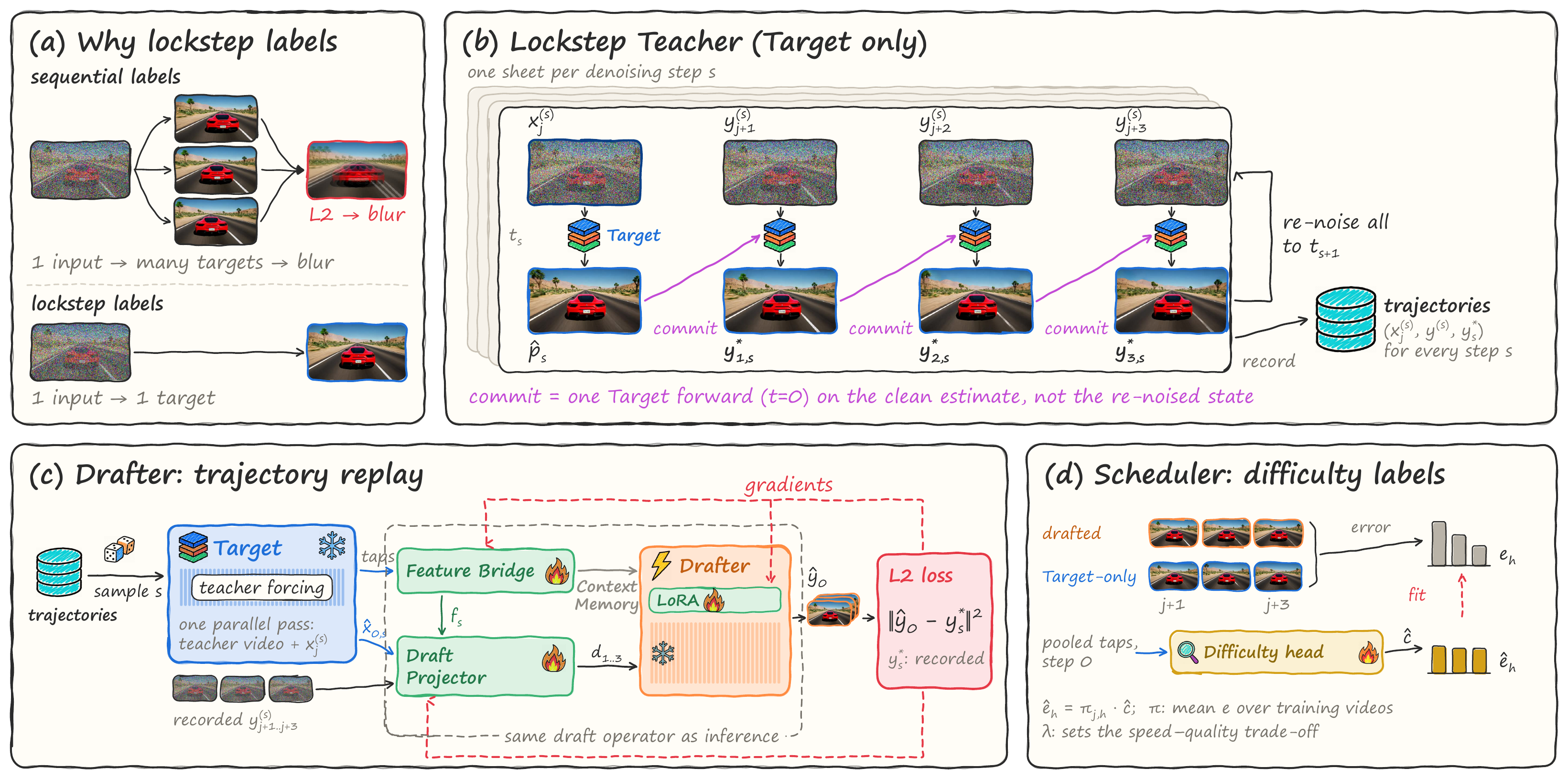}
  \caption{Training. (a)--(c)~Lockstep trajectory distillation. (a)~Target-only labels depend on noise drawn after the current step, so L2 regression averages many targets into a blur; lockstep labels are fixed by the Drafter's inputs. (b)~The Lockstep Teacher runs the lockstep schedule with the Target alone and records it. (c)~Replaying recorded steps through the inference-time draft operator trains only the Bridge, the Projector and the LoRA. (d)~Replay against Target-only continuations gives each drafted frame's error $e_h$; its mean over training videos is the prior $\pi$, and the difficulty head predicts the log of the video's mean $e_h/\pi_{j,h}$ from pooled Target features at step 0 of anchor $j$.}
  \label{fig:training}
\end{figure*}

\Cref{fig:method} shows inference (pseudocode in \cref{app:algorithms}). The Drafter comes first, as the scheduler predicts its error.

\subsection{Lockstep Speculative Decoding}
\label{sec:lockstep}

\paragraph{Lockstep drafting.} At step $s$, the Target denoises the anchor $x_j^{(s)}$ at $t_s$, producing its clean estimate $\xhat$ and the hidden states of four of its layers (taps). The Drafter denoises the drafts $y_{j+1}^{(s)},\dots,y_{j+k}^{(s)}$ at the same $t_s$, conditioned on the in-flight features $f_s=\mathrm{Bridge}(\text{taps})$ and on $\xhat$. Anchor and drafts share the noise level and the re-noising rule at every step, unlike the staggered per-frame noise levels of schedules in the style of Diffusion Forcing \citep{diffusionforcing}. Deciding $k$ after Target step 0 adds no waiting, since Drafter step 0 needs it anyway.

\paragraph{Drafter inputs.} The Feature Bridge maps the concatenated outputs of Target layers 4, 16, 28 and 40 to the Drafter width with Linear--SiLU--Linear. The Draft Projector concatenates, at each spatial position, the in-flight feature and the Drafter's frozen patch embeddings of the noisy draft and of $\xhat$, and maps them linearly to a draft token $d_h$, so the anchor enters every draft token. The Context Memory $m_i$ of a committed frame $i$ is the Bridge output of the Target's taps in its commit forward. The Drafter reads $[m_{j-3}, m_{j-2}, m_{j-1} \mid d_1,\dots,d_k]$ under a block-causal mask ($d_h$ attends to the memory and to $d_1,\dots,d_h$), so one Drafter serves every $k$. Only the LoRA \citep{lora} of rank 128, the Bridge and the Projector are trained, about 216M parameters (\cref{app:impl}).

\paragraph{Commit by the Target.} After the last step, the Target runs one $t=0$ forward on each of frames $j,\dots,j{+}k$ in order, which writes their keys and values into the KV cache and yields their Context Memory, as for a frame it generated itself. Both models' memories thus hold only Target encodings. The frozen Target keeps its generation ability; a new Target needs only these modules retrained.

\subsection{Lockstep Trajectory Distillation}
\label{sec:distill}

\paragraph{Naive labels are ambiguous.} At step $s$, the Drafter sees only the anchor's in-flight state, but in a Target-only rollout frame $j{+}1$ depends on the final anchor and hence on noise drawn after step $s$. One Drafter input thus has many labels, and L2 regression learns their blurred conditional mean (\cref{fig:training}a), as Causal Forcing argues for ODE initialization \citep{causalforcing}. Labels from ground-truth videos have the same problem, so we use them only for a warm-up (Stage~I).

\paragraph{Lockstep Teacher.} The Lockstep Teacher runs the Target alone under the information structure of inference (\cref{fig:training}b). At step $s$, it denoises the anchor to $\hat{p}_s$ and commits it at $t=0$, then predicts the clean frame $j{+}1$ at $t_s$ as the label $y^*_{1,s}$, commits it, and so on up to frame $j{+}3$. It records $(x_j^{(s)}, y^{(s)}, y^*_s)$ and re-noises all frames to $t_{s+1}$ with the inference noise; committing the clean estimate rather than the re-noised state keeps noise out of the KV cache. The labels depend only on what the Drafter sees, and the teacher's output is what inference would give with a Drafter that reproduced the Target exactly: the reference trajectory for lockstep inference. This reference is defined under the lockstep information structure, rather than against a Target-only continuation, which waits for the anchor's fully denoised commit before generating future frames.

\paragraph{Training stages.} In Stage~I, the Drafter predicts the next ground-truth frame under teacher forcing with a timestep-weighted flow-matching loss. In Stage~II (trajectory replay, \cref{fig:training}c), each sample draws a step $s$; the Target runs one teacher-forcing forward with its noisy branch replaced by the recorded $x_j^{(s)}$, and the Drafter applies the inference-time draft operator to the recorded $y^{(s)}$, with the loss $\mathcal{L}=\sum_{h}\lVert \hat{y}_{0,j+h}-y^*_{h,s}\rVert^2$. We train Stage~I with $k=1$, then Stage~II with $k=1$ and $k=3$, each warm-started from the previous stage, on 4000 recorded trajectories (\cref{app:impl}).

\subsection{Lookahead Scheduling}
\label{sec:scheduling}

\begin{table*}[t]
  \caption{Speed and quality at five values of $\lambda$. $\rho$: fraction of drafted latent frames. Generation-loop speedups are calibrated-model predictions: a length-aware FLOPs model is applied to the actual routes and calibrated on fixed-route measurements (\cref{app:cost}). VBench subset scores $\times100$; rows below Target-only give differences, except the absolute dynamic degree, read in both directions.}
  \label{tab:main}
  \vskip 0.05in
  \begin{center}
    \begin{small}
      \setlength{\tabcolsep}{3.5pt}
      \begin{tabular}{lcccrrrrrrrr}
        \toprule
         & & Target & Speedup & \multicolumn{8}{c}{VBench subset ($\times100$)} \\
        \cmidrule(l){5-12}
        $\lambda$ & $\rho$ & forwards & (calibrated) & Subject & Backgr. & Aesth. & Imaging & Multi. & Spatial & Overall & Dynamic \\
        \midrule
        Target-only & 0 & 105 & $1.00\times$ & 97.68 & 97.70 & 69.11 & 71.78 & 83.85 & 91.52 & 24.53 & 40.62 \\
        0.32 & 14.5\% & 92.8 & $1.13\times$ & 0.00 & $-0.04$ & $-0.23$ & $-0.37$ & $-2.34$ & $+0.03$ & $-0.03$ & 40.62 \\
        0.62 & 24.0\% & 84.8 & $1.25\times$ & $+0.02$ & $+0.05$ & $-0.31$ & $-0.56$ & $-2.34$ & $-3.09$ & $-0.03$ & 43.75 \\
        1.09 & 35.5\% & 75.2 & $1.41\times$ & $+0.11$ & $+0.04$ & $-0.48$ & $-0.58$ & $-3.65$ & $-2.74$ & $-0.06$ & 40.62 \\
        1.90 & 49.6\% & 63.4 & $1.68\times$ & $+0.20$ & $+0.05$ & $-0.60$ & $-0.67$ & $-3.39$ & $-3.75$ & $-0.08$ & 40.62 \\
        3.25 & 55.6\% & 58.3 & $1.84\times$ & $+0.19$ & $+0.05$ & $-0.86$ & $-0.88$ & $-3.39$ & $-3.75$ & $-0.22$ & 46.88 \\
        \bottomrule
      \end{tabular}
    \end{small}
  \end{center}
  \vskip -0.1in
\end{table*}

\paragraph{Difficulty labels.} We replay inference on the lockstep trajectories (\cref{fig:training}d). For each draft group, $B_h$ is the frame drafted by the trained Drafter, $A_h$ is the Target-only continuation from the same committed state under the same noise, and $A'_h$ differs from $A_h$ only in its re-noising noise. The label $e_{j,h}=\mathrm{MSE}(B_h,A_h)/\mathrm{floor}_{j,h}$ divides by the median of $\mathrm{MSE}(A'_h,A_h)$ at anchors near $j$, so $e=1$ means that the drafting error equals the difference between two Target samples that differ only in noise (\cref{app:scheduler}). Thus, $A_h$ supplies the same-context Target reference, while $A'_h$ estimates the local stochastic floor; the normalized label measures drafting error relative to that floor.

\paragraph{Anchor difficulty and position prior.} The prior $\pi_{j,h}$ averages $e_{j,h}$ over training groups with anchors in $j\pm1$. The video coefficient $\phi_v$ averages $e_{j,h}/\pi_{j,h}$ over groups in video $v$. At a matched budget on the validation split, a video-level score captures at least 80\% of the oracle's gain over random allocation, unlike a position-only score. We use $\log\phi_v$ as the regression target (\cref{app:scheduler}). At each candidate anchor reached during generation, the 5.3M-parameter head reads the spatially pooled Target taps $z_{v,j}$ from step 0 and the index $j$. It predicts $\hat{c}_{v,j}=\exp(\mathrm{Head}(z_{v,j},j))$ and sets $\ehat_{j,h}=\pi_{j,h}\hat{c}_{v,j}$. The scheduler uses this estimate immediately, without averaging over later anchors.

\paragraph{Prefix rule and budget $\lambda$.} At each candidate anchor,
\begin{equation}
k=\operatorname*{arg\,min}_{k\in\{0,1,2,3\}}\;\sum_{h=1}^{k}\bigl(\ehat_{j,h}-\lambda\bigr),
\label{eq:prefix}
\end{equation}
where the empty sum is zero and ties go to the smaller $k$; drafts form a prefix because the block-causal Drafter generates them in order. The parameter $\lambda$ rewards each drafted frame, trading off draft length against cumulative predicted error rather than imposing a per-frame error threshold. With $\lambda\le0$, SpecAhead reduces to Target-only generation, and with $\lambda$ large enough it follows the densest route. We use $\lambda\in\{0.32, 0.62, 1.09, 1.90, 3.25\}$ (\cref{app:scheduler}), which gives $\rho$ from 14.5\% to 55.6\% on the evaluation set.

\section{Experiments}
\label{sec:experiments}

\begin{figure}[t]
  \centering
  \includegraphics[width=\columnwidth]{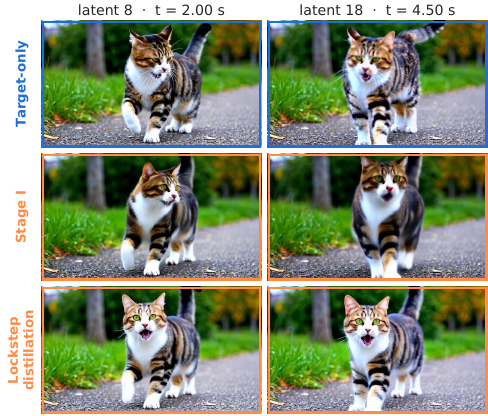}
  \caption{Drafted frames at latents 8 and 18 (one frame drafted at each of latents 3, 8, 13 and 18), same prompt and seed. The Stage~I Drafter loses the fur texture; the Drafter trained by lockstep trajectory distillation keeps it. More in \cref{app:ablations}.}
  \label{fig:train-qual}
\end{figure}

\begin{figure*}[t]
  \centering
  \includegraphics[width=\textwidth]{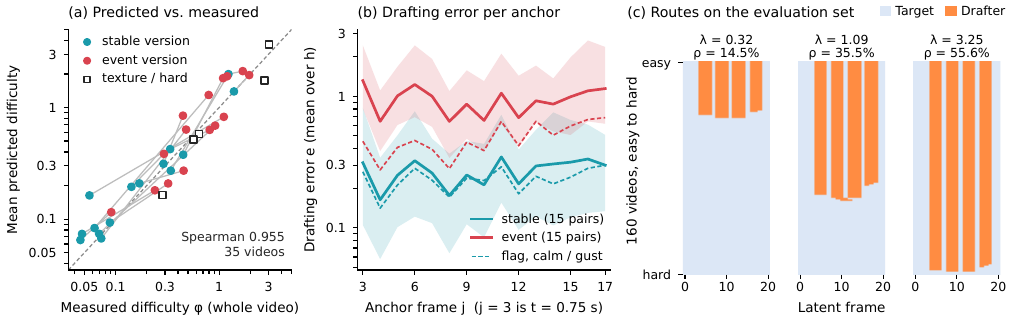}
  \caption{Difficulty and scheduling. (a)~Mean prediction $\cmean_v$ across all candidate indices versus measured video difficulty $\phi_v$ for 35 probes; lines join stable and event versions. (b)~Drafting error per anchor for the 15 pairs (geometric mean, interquartile range); dashed: the flag pair of \cref{fig:teaser}(d). (c)~Routes for the 160 evaluation videos, ordered from easy to hard, at three $\lambda$ (orange: Drafter; pale blue: Target).}
  \label{fig:difficulty}
\end{figure*}

\subsection{Setup}
\label{sec:setup}

\paragraph{Models and evaluation.} The Target is a 14B few-step causal model based on Wan2.1-T2V-14B \citep{wan}, trained with stages 2 and 3 of Causal Forcing (ODE initialization from an autoregressive teacher, then DMD) \citep{causalforcing}, sampled with four steps, a shift of 5, no classifier-free guidance and BF16. The Drafter starts from the frame-wise 1.3B few-step model released by Causal Forcing. All comparisons share the same noise (\cref{app:impl}). We evaluate on a subset of VBench \citep{vbench} with 160 official English prompts and one seed each, with eight dimensions in \cref{tab:main} and all 16 in \cref{app:full-eval}. Dynamic degree counts videos above a motion threshold, so we read it in both directions: collapsed routes score higher on it.

\paragraph{Speed.} We report only the speedup of the \emph{generation loop}, which covers denoising and commits, including the Drafter, scheduling and feature transfer: the mean Target-only time divided by the mean time of a setting (\cref{app:speed}). On fixed routes, measurements reach 99.3--99.9\% of a FLOPs model with the Drafter overlapped (\cref{app:cost}, \cref{fig:speed}). We therefore compute each $\lambda$ operating point from its actual route with a length-aware FLOPs model calibrated on those measurements, rather than timing every route separately. This preserves the position-dependent cost needed to extrapolate to longer streams or different video lengths; the resulting $\lambda$ values are calibrated-model predictions, not direct timings at each setting.

\subsection{Main Results}
\label{sec:main}

As $\lambda$ grows from 0.32 to 3.25, $\rho$ rises from 14.5\% to 55.6\% and the calibrated generation-loop speedup from $1.13\times$ to $1.84\times$ (\cref{tab:main}); on the fixed route with $\rho=51.4\%$, the measured speedup is $1.73\times$ (\cref{fig:speed}). Aesthetic and imaging quality decrease monotonically with $\lambda$, by at most 0.86 and 0.88 points. Multiple objects drops by 2.34--3.65 points at every operating point, and spatial relationship is unchanged at $\lambda=0.32$ ($+0.03$) but drops by 2.74--3.75 points above it. Subject and background consistency change by at most 0.20 points, overall consistency by at most 0.22, and color is 1.44 points lower at every $\lambda$ (\cref{app:full-eval}).

\subsection{Ablations}
\label{sec:ablations}

\begin{figure*}[t]
  \centering
  \includegraphics[width=\textwidth]{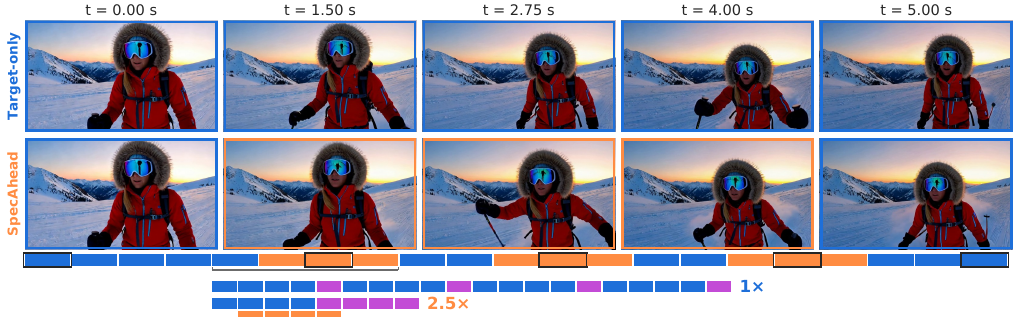}
  \caption{Target-only generation (top) and SpecAhead (bottom), same prompt and seed; orange: drafted, blue: Target frames; the strip shows the route of all 21 latent frames. Bottom: the bracketed group to time scale, one cell per Target forward (blue: denoising step; purple: commit; orange: Drafter step, run alongside), 20 forwards with Target-only generation and 8 with SpecAhead. The whole video has a calibrated speedup of $1.54\times$ (as in \cref{tab:main}); prompt in \cref{app:qualitative}.}
  \label{fig:qualitative}
\end{figure*}

\paragraph{Training the Drafter.} With one frame drafted at each of latents 3, 8, 13 and 18, we compare the Drafter after Stage~I and after Stage~II ($k=1$). Lockstep trajectory distillation raises subject consistency from 97.61 to 97.97, imaging quality from 70.87 to 71.81, spatial relationship from 89.84 to 93.19 and aesthetic quality from 68.72 to 69.02, while dynamic degree falls from 56.25 to 37.50 (Target-only: 40.62). Stage~I drafts are soft, whereas the distilled Drafter keeps the detail of the nearby Target frames (\cref{fig:train-qual}); the gap varies by prompt (\cref{app:ablations}).

\begin{table}[t]
  \caption{Drafter inputs. MSE of sampled drafts relative to configuration A, with one frame drafted at a time under teacher forcing on ground-truth history (50 UniPC steps \citep{unipc}, 10 samples). F is our final configuration.}
  \label{tab:inputs}
  \vskip 0.05in
  \begin{center}
    \begin{small}
      \setlength{\tabcolsep}{3.2pt}
        \begin{tabular}{lcccr}
        \toprule
         & Context & Clean & Latent & Pixel \\
         & memory & estimate & MSE & MSE \\
        \midrule
        A & full history & \checkmark & 0.1741 & 0.0229 \\
        B & none & \checkmark & $+12.82\%$ & $+11.81\%$ \\
        C & none & -- & $+24.08\%$ & $+27.15\%$ \\
        D & full history & -- & $+9.47\%$ & $+7.83\%$ \\
        E & last 3 frames & -- & $+14.84\%$ & $+10.38\%$ \\
        F & last 3 frames & \checkmark & $+9.93\%$ & $+9.05\%$ \\
        \bottomrule
      \end{tabular}
    \end{small}
  \end{center}
  \vskip -0.1in
\end{table}

\paragraph{Drafter inputs.} In this teacher-forced reconstruction test, removing Context Memory (B vs.\ A) raises the single-step error at five denoising levels by 12.50--55.71\%, more at lower noise (\cref{app:ablations}). With a window of $W=3$, the clean estimate lowers latent MSE by 4.27\% and pixel MSE by 1.21\% (F vs.\ E). The full history is better, but $W=3$ keeps the Drafter's cost independent of the video length, so we use F.

\paragraph{Where drafting starts.} The Drafter's teacher-forced prediction of latent 0, which has no earlier frame, is blurred and doubled; from latent 5 on it matches the ground-truth frame closely (\cref{fig:context}). The two fixed routes drafting from latent 1 collapse (subject consistency 93.9 and 91.1 against 97.7, scene 13.7 and 16.0 against 24.2), whereas single groups from latent 5, 10 or 15 stay close to Target-only generation (\cref{app:full-eval}). Frames 0--2 therefore come from the Target.

\subsection{Difficulty and Scheduling}
\label{sec:difficulty}

\paragraph{Matched-budget routing.} To isolate placement from the amount of drafting, each paired route uses the same number and ordered lengths of draft groups per video and varies only their positions. We summarize the 11 dimensions with one aggregate score: each paired change from Target-only is standardized by the bootstrap scale of the Target-only re-noising comparison and then averaged with equal weights, with dynamic degree oriented by absolute deviation. Thus Table~\ref{tab:routing} reports a single route-level diagnostic rather than separate metric percentages. Difficulty-guided routing has the highest point estimate and improves over fixed routing by $+0.1496$ aggregate units (95\% CI $[+0.0095,+0.3195]$), with random routing between them by point estimate.

\paragraph{Difficulty signal.} For each of the 35 probes (\cref{app:special}), we average the predictions on the original scale over all candidate indices, $\cmean_v=\frac{1}{15}\sum_{j=3}^{17}\hat{c}_{v,j}$. Across videos, $\cmean_v$ and measured difficulty $\phi_v$ have a Spearman rank correlation of 0.955 (\cref{fig:difficulty}a).

\begin{table}[t]
  \caption{Matched-budget routing on the VBench subset. The three routes match the number and ordered lengths of draft groups per video, varying only their positions. Each entry is the single aggregate score obtained by averaging standardized changes from Target-only across 11 dimensions. The last row compares difficulty-guided with fixed routing. Brackets show 95\% paired-bootstrap intervals.}
  \label{tab:routing}
  \vskip 0.05in
  \begin{center}
    \begin{small}
      \setlength{\tabcolsep}{3.2pt}
      \begin{tabular}{lr}
        \toprule
        Route & Aggregate score [95\% CI] \\
        \midrule
        Target-only (reference) & $0$ \\
        Difficulty-guided routing & $-0.1205\;[-0.3514,+0.0663]$ \\
        Random routing & $-0.2233\;[-0.4949,-0.0056]$ \\
        Fixed routing & $-0.2701\;[-0.5684,-0.0466]$ \\
        \midrule
        Paired difference & $+0.1496\;[+0.0095,+0.3195]$ \\
        \bottomrule
      \end{tabular}
    \end{small}
  \end{center}
  \vskip -0.1in
\end{table}

\paragraph{How the scheduler allocates.} On the 160 evaluation videos (\cref{app:scheduler}), 43, 70, 104, 141 and 157 videos draft at least one group at the five values of $\lambda$ (\cref{fig:difficulty}c). At $\lambda=1.09$, 21 videos with low mean predicted difficulty of the special prompt set draft the full 12 frames, while 11 hard videos, including all four boxing videos, the kittens and the breakdance, draft none.

\subsection{Qualitative Comparison}
\label{sec:qualitative}

In \cref{fig:qualitative}, anchors 4, 9 and 14 each draft three frames ($\rho=42.9\%$). The first five frames come from the Target with the same noise and are identical; later, poses and motion details differ, but appearance, scene and sharpness stay consistent. The bracketed group needs 8 Target forwards instead of 20: $2.5\times$ fewer, not $4\times$, as each frame still needs its own commit. \Cref{app:qualitative} has four more prompts.

\section{Limitations}
\label{sec:limitations}

Drafted frames differ from Target-only results, so the speedup is lossy (\cref{sec:main}). The scheduler updates difficulty at each visited anchor, but keeps the chosen length fixed within a group. We validate on 5-second videos and one Wan2.1 model pair; longer videos need a position prior over more anchors. All experiments are text-to-video, and frame-by-frame control inputs allow drafting only while they do not change.

\section{Conclusion}
\label{sec:conclusion}

SpecAhead predicts, then drafts: Lookahead Scheduling decides how many frames to draft, and Lockstep Speculative Decoding lets a small model, trained by lockstep trajectory distillation, denoise in lockstep with a large one while the large model writes the memory. The Target stays frozen, the method is orthogonal to step distillation, and one $\lambda$ spans Target-only generation to the densest route. For world models and streaming generation, this adapts draft length to the current context while the large model alone maintains the world state. Next steps are action-conditioned world models, longer videos, other model pairs, within-group adaptation, and combination with caching and quantization.


\section*{Impact Statement}

This paper presents work whose goal is to advance the field of Machine Learning. There are many potential societal consequences of our work, none which we feel must be specifically highlighted here.

\section*{AI Disclosure Statement}

Generative AI tools were used to assist with identifying potentially relevant literature and organizing themes for the related work discussion. The authors independently located and read the cited sources and verified all bibliographic information and claims attributed to prior work. AI generated summaries were not treated as authoritative sources.

\bibliography{references}
\bibliographystyle{icml2027}

\newpage
\appendix
\crefalias{section}{appendix}
\onecolumn
\raggedbottom
\renewcommand{\thefigure}{A\arabic{figure}}
\renewcommand{\theHfigure}{A\arabic{figure}}
\renewcommand{\thetable}{A\arabic{table}}
\renewcommand{\theHtable}{A\arabic{table}}
\setcounter{figure}{0}
\setcounter{table}{0}

\section{Implementation Details}
\label{app:impl}

\Cref{tab:impl} lists the settings. Parameter counts are computed from the module structure. The Target and the Drafter base are frozen throughout; only the LoRA, the Feature Bridge and the Draft Projector are trained for the Drafter, and the difficulty head is trained separately afterwards.

\begin{table}[H]
  \caption{Architecture and training settings.}
  \label{tab:impl}
  \vskip 0.05in
  \begin{center}
    \begin{small}
      \begin{tabular}{>{\raggedright\arraybackslash}p{0.22\textwidth}>{\raggedright\arraybackslash}p{0.70\textwidth}}
        \toprule
        Item & Setting \\
        \midrule
        Output & $832\times480$, 81 RGB frames, 16\,fps \\
        Latent & 21 frames $\times$ 16 channels $\times$ $60\times104$; 1560 tokens per frame after $2\times2$ patches \\
        Denoising & $S=4$; timesteps 1000, 750, 500, 250 with shift 5 ($\sigma$ = 1.0, 0.9375, 0.8333, 0.625); no classifier-free guidance; BF16 \\
        Text conditioning & both models cross-attend to the UMT5 embedding of the prompt \citep{umt5} \\
        Noise & the initial noise of a prompt uses its seed $s$, and re-noising at step $i$ uses seed $s+10^6+i$, so all compared settings share the same noise \\
        Target & causal Wan2.1-T2V-14B trained with stages 2 and 3 of Causal Forcing; 40 layers, width 5120; frozen \\
        Drafter base & frame-wise few-step causal Wan2.1-T2V-1.3B released by Causal Forcing; 30 layers, width 1536; frozen \\
        LoRA & rank 128, alpha 128, on the query, key, value and output projections of self- and cross-attention and on both FFN linear layers of every Drafter layer (300 linear layers); about 175.0M parameters \\
        Target taps & outputs of Target layers 4, 16, 28 and 40 \\
        Feature Bridge & concatenation ($4\times5120$) $\to$ Linear $\to$ SiLU $\to$ Linear $\to$ 1536; about 33.8M parameters \\
        Draft Projector & concatenation ($3\times1536$) $\to$ Linear $\to$ 1536; about 7.1M parameters \\
        Drafter context & $W=3$ committed frames (Context Memory); $k\in\{0,1,2,3\}$ at candidate anchors $3\le j\le17$; memory frames use the time modulation of $t=0$ and drafts that of $t_s$, and temporal position encodings use the true frame positions; under the block-causal mask, each memory frame attends only to itself and $d_h$ attends to all memory frames and to $d_1,\dots,d_h$, so one Drafter serves every $k$ and raising $k$ adds no parameters \\
        Difficulty head & LayerNorm(20480) $\to$ concatenate $[j/20,(j/20)^2]$ $\to$ Linear(20482, 256) $\to$ SiLU $\to$ Linear(256, 1), clipped to $[-12,12]$, then $\exp$; about 5.3M parameters. Input: FP32 mean over the 1560 tokens of each tap at step 0 of the current anchor $j$, stored in FP16 \\
        Position prior & $15\times3$ table over $j=3,\dots,17$ and $h=1,2,3$ (\cref{tab:prior}) \\
        Lockstep Teacher & 4000 trajectories with randomly placed draft groups of three frames; $2\cdot3+1=7$ Target forwards per step \\
        Stage~II, $k=3$ & global batch 64; 2000 planned steps; the checkpoint at step 1500 is used in all experiments with $k=3$; loss in FP32 without timestep weighting \\
        Stage~I inputs & one teacher-forcing Target forward on a clean and a noisy copy of a ground-truth video provides the Context Memory, the in-flight features and the clean estimates; the label is the next ground-truth frame \\
        Difficulty head training & AdamW, learning rate $3\times10^{-4}$, weight decay 0.01, batch 256, at most 100 epochs, early stopping with patience 15; seeds 7, 17 and 27, selected by validation loss; video-level target \\
        \bottomrule
      \end{tabular}
    \end{small}
  \end{center}
\end{table}

\section{Algorithms}
\label{app:algorithms}

\Cref{alg:inference} gives inference for one video, \cref{alg:teacher} the Lockstep Teacher for one draft group, and \cref{alg:replay} the replay that produces the difficulty labels. $T$ and $D$ denote the Target and the Drafter, and $\mathrm{Embed}$ is the Drafter's frozen patch embedding.

\begin{algorithm}[H]
  \caption{SpecAhead inference for one video}
  \label{alg:inference}
  \begin{algorithmic}
    \STATE {\bfseries Input:} prompt, budget $\lambda$, position prior $\pi$, difficulty head
    \STATE Generate and commit frames 0, 1 and 2 with the Target; $j\leftarrow3$
    \WHILE{$j\le20$}
      \IF{$j>17$}
        \STATE Generate and commit frame $j$ with the Target; $j\leftarrow j+1$
      \ELSE
        \STATE $\hat{x}_{0,0},\text{taps}\leftarrow T(x_j^{(0)},t_0\mid\text{KV cache})$ \hfill Target step 0
        \STATE $z_{v,j}\leftarrow$ spatial mean of the taps; $\hat{c}_{v,j}\leftarrow\exp(\mathrm{Head}(z_{v,j},j))$
        \STATE $\hat{e}_{j,h}\leftarrow\pi_{j,h}\,\hat{c}_{v,j}$ for $h=1,2,3$; $k\leftarrow\arg\min_{k}\sum_{h\le k}(\hat{e}_{j,h}-\lambda)$
        \IF{$k=0$}
          \STATE Finish steps 1--3 of frame $j$ with the Target and commit it; $j\leftarrow j+1$
        \ELSE
          \STATE Draw $y^{(0)}_{j+1},\dots,y^{(0)}_{j+k}$ from the initial noise
          \FOR{$s=0$ {\bfseries to} $3$}
            \STATE If $s>0$: $\hat{x}_{0,s},\text{taps}\leftarrow T(x_j^{(s)},t_s\mid\text{KV cache})$
            \STATE $f_s\leftarrow\mathrm{Bridge}(\text{taps})$; $d_h\leftarrow\mathrm{Projector}\bigl(f_s,\mathrm{Embed}(y^{(s)}_{j+h}),\mathrm{Embed}(\hat{x}_{0,s})\bigr)$ for $h=1,\dots,k$
            \STATE $v^D_{1..k}\leftarrow D([m_{j-3},m_{j-2},m_{j-1}\mid d_1,\dots,d_k],t_s)$; $\hat{y}_{0,j+h}\leftarrow y^{(s)}_{j+h}-\sigma_s v^D_h$
            \STATE If $s<3$: re-noise $\hat{x}_{0,s}$ and $\hat{y}_{0,j+1..j+k}$ to $t_{s+1}$ with $\epsilon^{(s+1)}$
          \ENDFOR
          \FOR{$i=j$ {\bfseries to} $j+k$}
            \STATE $\text{KV cache},\text{taps}_i\leftarrow T(x_i,t=0\mid\text{KV cache})$; $m_i\leftarrow\mathrm{Bridge}(\text{taps}_i)$ \hfill commit
          \ENDFOR
          \STATE $j\leftarrow j+k+1$
        \ENDIF
      \ENDIF
    \ENDWHILE
  \end{algorithmic}
\end{algorithm}

\begin{algorithm}[H]
  \caption{Lockstep Teacher for one draft group (anchor $j$, three drafted frames)}
  \label{alg:teacher}
  \begin{algorithmic}
    \STATE {\bfseries Input:} KV cache of frames $<j$; noisy anchor $x_j^{(0)}$ and drafts $y^{(0)}_{j+1},y^{(0)}_{j+2},y^{(0)}_{j+3}$
    \FOR{$s=0$ {\bfseries to} $3$}
      \STATE $\hat{p}_s\leftarrow$ clean estimate of $T(x_j^{(s)},t_s)$; commit $\hat{p}_s$ at $t=0$ \hfill same computation as at inference
      \FOR{$h=1$ {\bfseries to} $3$}
        \STATE $y^*_{h,s}\leftarrow$ clean estimate of $T(y^{(s)}_{j+h},t_s)$ \hfill sees $\hat{p}_s$ and $y^*_{<h,s}$
        \STATE If $h<3$: commit $y^*_{h,s}$ at $t=0$
      \ENDFOR
      \STATE Record $(x_j^{(s)},y^{(s)}_{j+1..j+3},y^*_s)$
      \STATE Re-noise all four frames to $t_{s+1}$ with the inference noise $\epsilon^{(s+1)}$; the commits of step $s{+}1$ replace those of step $s$
    \ENDFOR
  \end{algorithmic}
\end{algorithm}

\begin{algorithm}[H]
  \caption{Replay that produces the difficulty labels (no Drafter update)}
  \label{alg:replay}
  \begin{algorithmic}
    \FOR{each recorded draft group with anchor $j\ge3$}
      \STATE Rebuild the KV cache and the Context Memory before anchor $j$ from the recorded frames
      \STATE $B_{1..3}\leftarrow$ inference with $k=3$: the Target denoises anchor $j$ and the trained Drafter drafts $j{+}1..j{+}3$ in lockstep
      \STATE $A_{1..3}\leftarrow$ Target-only generation of $j{+}1..j{+}3$ from the same committed state with the same noise
      \STATE On a subset of 500 trajectories: $A'_{1..3}\leftarrow$ the same, with different re-noising noise
      \STATE Commit the recorded frames and continue with the next group
    \ENDFOR
    \STATE $e_{j,h}\leftarrow\mathrm{MSE}(B_h,A_h)/\mathrm{floor}_{j,h}$
  \end{algorithmic}
\end{algorithm}

On 8 sampled trajectories, the first group of the replay matches real inference ($B$) and real Target-only generation ($A$) element by element.

\section{Cost Derivation and Speed Model}
\label{app:cost}

\paragraph{Forward counts.} Target-only generation runs $S{+}1$ Target forwards per frame: $S$ denoising steps and one commit. In a draft group with $k$ drafted frames, the Target runs $S$ denoising steps and one commit for the anchor and one commit per drafted frame, $S{+}1{+}k$ forwards, instead of $(S{+}1)(k{+}1)$; the Drafter runs $S$ forwards for the whole group. With $n$ drafted frames, a 21-frame video takes $105-4n$ Target forwards. The densest route has 9 Target frames and 12 drafted frames, so it takes $9\cdot5+12=57$ Target forwards, $105/57=1.84\times$ fewer.

\paragraph{Steady-state speedup.} If Drafter step $s$ is fully hidden behind Target step $s{+}1$ and all Target forwards take the same time, the time of a group is proportional to its Target forwards, and a long stream of groups with $k$ drafted frames gives \cref{eq:steady}. Under step distillation from $S_0$ to $S$ steps, Target-only time per frame drops by $(S_0{+}1)/(S{+}1)$, and SpecAhead at $S$ steps multiplies this by $(S{+}1)(k{+}1)/(S{+}1{+}k)$; for $k=3$ this factor is $2.5\times$ at $S=4$ and $2.0\times$ at $S=2$.

\paragraph{FLOPs model.} A Target forward at latent $i$ costs $f(i)=40+2i$ TFLOP for the 14B Target with 1560 tokens per frame; attention to the cached frames makes the cost grow with $i$. A commit costs one forward at the same position, and the Drafter is assumed to be overlapped. A route $r$ therefore costs $\sum_{i}f(i)+4\sum_{i:\,r_i=\mathrm{M}}f(i)$ TFLOP of Target compute: one commit for every frame and four denoising steps for every Target frame. Because it sums a position-dependent cost over the route, the model can be applied to longer streams or different video lengths without changing the accounting rule. Target-only generation costs $5\sum_i f(i)=6300$ TFLOP and the densest route 3324 TFLOP, a ratio of $1.895$. The theoretical speedup of a set of routes is 6300 divided by their mean cost.

\begin{figure}[ht]
  \centering
  \includegraphics[width=3.25in]{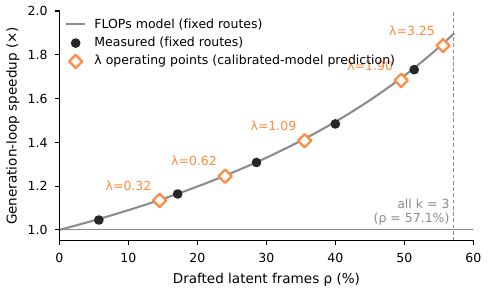}
  \caption{Generation-loop speedup versus the fraction $\rho$ of drafted latent frames. Line: FLOPs model of the fixed routes; filled circles: measured on these routes, at 99.3--99.9\% of the model (\cref{tab:fixed-speed}); diamonds: calibrated-model predictions for the five $\lambda$ operating points of \cref{tab:main}, obtained from their actual routes. The position-dependent model also supports extrapolation to longer streams, while the diamonds are not direct timings at each $\lambda$. The dashed line marks the densest route, where every anchor drafts $k=3$ frames.}
  \label{fig:speed}
\end{figure}

\paragraph{Calibration.} On the fixed routes (\cref{tab:fixed-speed}), let $r(\rho)$ be the ratio of the measured to the modeled speedup. We interpolate $r$ linearly in $\rho$, with $r(0)=1$, and hold it constant above $\rho=51.4\%$; the calibrated-model prediction for a $\lambda$ operating point is its theoretical speedup times $r(\rho)$. This separates the length-aware route accounting from the hardware-dependent correction measured on a small set of routes: it lets us evaluate actual scheduler routes and provides a principled basis for longer-stream extrapolation without claiming direct timing measurements at every length. \Cref{tab:lambda-speed} gives the result, and \cref{fig:speed} shows the model, the measurements and the calibrated-model predictions together.

\begin{table}[H]
  \caption{Generation-loop speed of the $\lambda$ operating points on the 160 evaluation videos. $\rho$ and the forward counts come from the actual routes; the theoretical speedup uses the length-aware FLOPs model, and the calibrated-model prediction incorporates the fixed-route calibration.}
  \label{tab:lambda-speed}
  \vskip 0.05in
  \begin{center}
    \begin{small}
      \begin{tabular}{cccccc}
        \toprule
        $\lambda$ & $\rho$ & Mean drafted frames & Mean Target forwards & Theoretical speedup & Calibrated speedup \\
        \midrule
        0.32 & 14.5\% & 3.05 & 92.8 & $1.136\times$ & $1.134\times$ \\
        0.62 & 24.0\% & 5.04 & 84.8 & $1.246\times$ & $1.245\times$ \\
        1.09 & 35.5\% & 7.46 & 75.2 & $1.414\times$ & $1.407\times$ \\
        1.90 & 49.6\% & 10.41 & 63.4 & $1.691\times$ & $1.683\times$ \\
        3.25 & 55.6\% & 11.68 & 58.3 & $1.850\times$ & $1.842\times$ \\
        \bottomrule
      \end{tabular}
    \end{small}
  \end{center}
\end{table}

The fixed route of \cref{fig:qualitative} (latents 5--7, 10--12 and 15--17 drafted) takes 69 Target forwards; its theoretical speedup is $1.549\times$ and its calibrated speedup is $1.539\times$. In \cref{fig:teaser}(d), the calm flag drafts latents 4--6, 8--10 and 12--14, also 69 Target forwards; the teaser reports the forward-count ratio $105/69=1.52\times$, while the method of this section gives $1.49\times$, since drafting later frames saves more FLOPs. The bracketed group in \cref{fig:qualitative} takes 20 Target forwards with Target-only generation and 8 with SpecAhead ($2.5\times$); by FLOPs (48, 50, 52 and 54 TFLOP at latents 4--7), it is 1020 versus 396 TFLOP ($2.58\times$).

\section{Scheduler Details}
\label{app:scheduler}

\paragraph{Data and noise floor.} The lockstep trajectories are split by prompt into 60/20/20 for training, validation and test. The second Target-only continuation $A'_h$ is computed on a subset of 500 trajectories. $\mathrm{floor}_{j,h}$ is the median of $\mathrm{MSE}(A'_h,A_h)$ over training groups at anchor $j$; when fewer than 20 groups are available at $j$, neighboring anchors are merged.

\paragraph{Overhead.} Each visited candidate anchor requires one spatial pooling of the taps, one difficulty-head forward, three multiplications and an argmin. The taps reflect the committed history, which can depend on earlier routing decisions. After drafting $k$ frames, the next anchor is $j+k+1$.

\paragraph{Position prior.} \Cref{tab:prior} lists $\pi_{j,h}$. It varies little with $h$.

\paragraph{Predicted difficulty on the evaluation set.} On the 160 evaluation videos, the video-level mean $\cmean_v$ has a median of 0.505 and 10th and 90th percentiles of 0.113 and 1.343.

\begin{table}[H]
  \caption{Position prior $\pi_{j,h}$: mean difficulty label of training groups with anchors in $j\pm1$.}
  \label{tab:prior}
  \vskip 0.05in
  \begin{center}
    \begin{small}
      \setlength{\tabcolsep}{4pt}
      \begin{tabular}{lccccccccccccccc}
        \toprule
        $j$ & 3 & 4 & 5 & 6 & 7 & 8 & 9 & 10 & 11 & 12 & 13 & 14 & 15 & 16 & 17 \\
        \midrule
        $h=1$ & 1.67 & 1.68 & 1.66 & 1.70 & 1.60 & 1.60 & 1.53 & 1.66 & 1.63 & 1.85 & 1.83 & 1.85 & 1.74 & 1.94 & 2.01 \\
        $h=2$ & 1.53 & 1.59 & 1.62 & 1.66 & 1.50 & 1.43 & 1.40 & 1.57 & 1.53 & 1.74 & 1.72 & 1.86 & 1.76 & 1.76 & 1.77 \\
        $h=3$ & 1.51 & 1.56 & 1.57 & 1.53 & 1.41 & 1.47 & 1.46 & 1.53 & 1.34 & 1.51 & 1.53 & 1.70 & 1.79 & 1.80 & 1.80 \\
        \bottomrule
      \end{tabular}
    \end{small}
  \end{center}
\end{table}

\paragraph{Choosing $\lambda$.} On the validation split, we computed, from the head's predictions and the prefix rule, the offline drafting fraction $\sum k/(3\times\text{number of candidate groups})$ as a function of $\lambda$, and took the five values of $\lambda$ whose fractions are closest to 10\%, 30\%, 50\%, 70\% and 90\%. This offline fraction counts every candidate anchor independently, so it differs from $\rho$ on generated videos, which Table~\ref{tab:schedule} reports.

\paragraph{Score selection.} Among the four scores compared on the validation split (\cref{sec:scheduling}), the video-level score was evaluated with a leave-one-out estimate of the video coefficient.

\begin{table}[H]
  \caption{Scheduling outcomes on the 160 evaluation videos. $\rho_{\max}=12/21$.}
  \label{tab:schedule}
  \vskip 0.05in
  \begin{center}
    \begin{small}
      \begin{tabular}{cccc}
        \toprule
        $\lambda$ & $\rho$ & $\rho/\rho_{\max}$ & Videos with drafts \\
        \midrule
        0.32 & 14.5\% & 25.4\% & 43 \\
        0.62 & 24.0\% & 42.0\% & 70 \\
        1.09 & 35.5\% & 62.2\% & 104 \\
        1.90 & 49.6\% & 86.7\% & 141 \\
        3.25 & 55.6\% & 97.3\% & 157 \\
        \bottomrule
      \end{tabular}
    \end{small}
  \end{center}
\end{table}

\section{Full Evaluation Results}
\label{app:full-eval}

\Cref{tab:full16} reports all 16 VBench dimensions of the subset for the five operating points, and \cref{tab:fixed-routes} the fixed routes used in \cref{sec:ablations}. Scores are $\times100$; the Target-only row gives absolute scores and the other rows the difference from it, except dynamic degree, which is absolute. In \cref{tab:fixed-routes}, all routes use the same Drafter as \cref{tab:main} with draft groups of three frames. The matched-budget routing comparison in \cref{tab:routing} is summarized only by its aggregate score.

\begin{table}[H]
  \caption{All 16 dimensions of the VBench subset at the five operating points.}
  \label{tab:full16}
  \vskip 0.05in
  \begin{center}
    \begin{small}
      \setlength{\tabcolsep}{5pt}
      \begin{tabular}{lrrrrrr}
        \toprule
        Dimension & Target-only & $\lambda=0.32$ & $0.62$ & $1.09$ & $1.90$ & $3.25$ \\
        \midrule
        Subject consistency & 97.68 & 0.00 & $+0.02$ & $+0.11$ & $+0.20$ & $+0.19$ \\
        Background consistency & 97.70 & $-0.04$ & $+0.05$ & $+0.04$ & $+0.05$ & $+0.05$ \\
        Motion smoothness & 98.49 & 0.00 & $+0.01$ & $+0.02$ & $-0.01$ & $-0.02$ \\
        Dynamic degree (absolute) & 40.62 & 40.62 & 43.75 & 40.62 & 40.62 & 46.88 \\
        Aesthetic quality & 69.11 & $-0.23$ & $-0.31$ & $-0.48$ & $-0.60$ & $-0.86$ \\
        Imaging quality & 71.78 & $-0.37$ & $-0.56$ & $-0.58$ & $-0.67$ & $-0.88$ \\
        Object class & 90.00 & 0.00 & 0.00 & 0.00 & 0.00 & 0.00 \\
        Multiple objects & 83.85 & $-2.34$ & $-2.34$ & $-3.65$ & $-3.39$ & $-3.39$ \\
        Human action & 68.75 & 0.00 & 0.00 & 0.00 & $+6.25$ & $+6.25$ \\
        Color & 90.67 & $-1.44$ & $-1.44$ & $-1.44$ & $-1.44$ & $-1.44$ \\
        Spatial relationship & 91.52 & $+0.03$ & $-3.09$ & $-2.74$ & $-3.75$ & $-3.75$ \\
        Scene & 24.22 & 0.00 & $-0.39$ & 0.00 & 0.00 & 0.00 \\
        Appearance style & 20.61 & 0.00 & $+0.03$ & $+0.13$ & $+0.01$ & $+0.01$ \\
        Temporal style & 24.72 & 0.00 & $-0.06$ & $-0.06$ & $-0.22$ & $-0.34$ \\
        Overall consistency & 24.53 & $-0.03$ & $-0.03$ & $-0.06$ & $-0.08$ & $-0.22$ \\
        Temporal flickering & 99.23 & $+0.02$ & $+0.01$ & $+0.01$ & $+0.01$ & $+0.01$ \\
        \bottomrule
      \end{tabular}
    \end{small}
  \end{center}
\end{table}

\begin{table}[H]
  \caption{Fixed routes. Each draft group drafts three consecutive latents starting at the listed positions; the last row is the densest route. Columns: subject consistency, aesthetic quality, imaging quality, multiple objects, spatial relationship, scene, background consistency, overall consistency and dynamic degree.}
  \label{tab:fixed-routes}
  \vskip 0.05in
  \begin{center}
    \begin{small}
      \setlength{\tabcolsep}{4pt}
      \begin{tabular}{lcrrrrrrrrr}
        \toprule
        Groups start at & $\rho$ & Subject & Aesth. & Imaging & Multi. & Spatial & Scene & Backgr. & Overall & Dynamic \\
        \midrule
        none (Target-only) & 0 & 97.68 & 69.11 & 71.78 & 83.85 & 91.52 & 24.22 & 97.70 & 24.53 & 40.62 \\
        1 & 14.3\% & $-3.75$ & $-2.46$ & $-0.60$ & $-11.72$ & $+2.11$ & $-10.55$ & $-2.29$ & $+0.13$ & 81.25 \\
        5 & 14.3\% & $+0.25$ & $-0.11$ & $-0.19$ & $+0.78$ & $-0.82$ & 0.00 & $+0.14$ & $-0.08$ & 40.62 \\
        10 & 14.3\% & $+0.01$ & $-0.01$ & $-0.19$ & 0.00 & $-0.06$ & $-0.39$ & $+0.05$ & $-0.11$ & 46.88 \\
        15 & 14.3\% & 0.00 & $+0.06$ & $-0.20$ & $-0.52$ & $-0.45$ & 0.00 & $-0.03$ & $-0.04$ & 43.75 \\
        3, 8, 13, 18 & 57.1\% & $+0.22$ & $-0.63$ & $-0.91$ & $-2.08$ & $-0.08$ & 0.00 & $+0.30$ & $-0.18$ & 46.88 \\
        1, 5, 9, 13, 17 & 71.4\% & $-6.59$ & $-4.66$ & $-2.33$ & $-19.79$ & $-2.85$ & $-8.20$ & $-3.81$ & $-0.31$ & 87.50 \\
        4, 8, 12, 16 & 57.1\% & $+0.20$ & $-0.86$ & $-0.88$ & $-3.39$ & $-3.75$ & 0.00 & $+0.05$ & $-0.22$ & 43.75 \\
        \bottomrule
      \end{tabular}
    \end{small}
  \end{center}
\end{table}

\section{Drafter Ablations}
\label{app:ablations}

\begin{figure}[ht]
  \centering
  \includegraphics[width=3.25in]{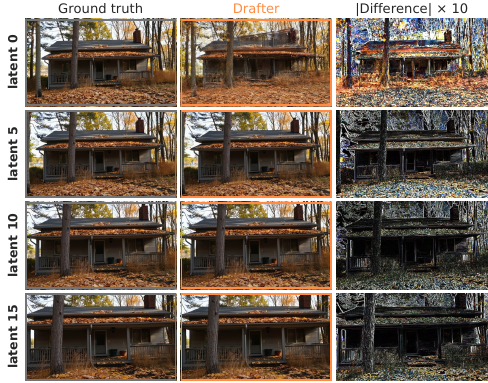}
  \caption{The Drafter needs committed context. Under teacher forcing with a ground-truth video as the history, the Drafter predicts one latent frame at a time. Columns: the ground-truth frame, the Drafter's prediction and their absolute difference amplified $10\times$. At latent 0 no earlier frame exists, and the prediction is blurred and doubled; from latent 5 on it matches the ground-truth frame closely.}
  \label{fig:context}
\end{figure}

\begin{figure}[ht]
  \centering
  \includegraphics[width=\textwidth]{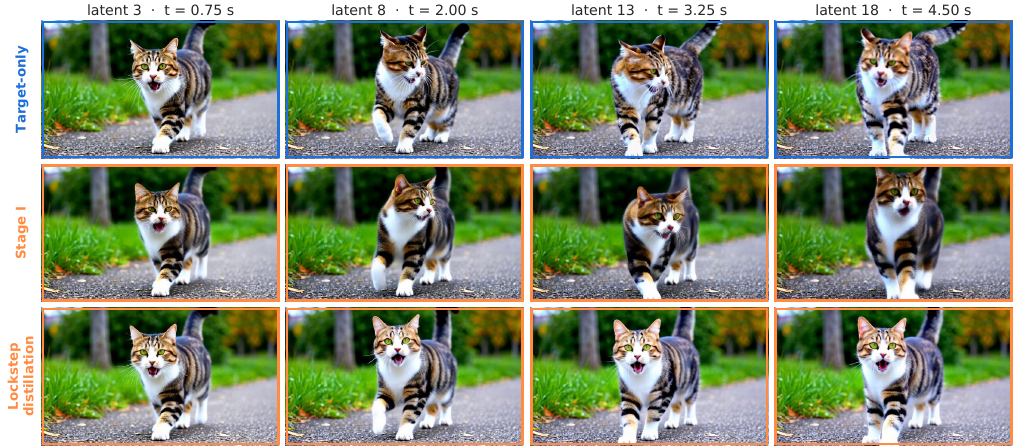}
  \caption{All four drafted positions for the prompt of \cref{fig:train-qual} (``a cat running happily'', the first prompt of the evaluation subset): one frame is drafted at each of latents 3, 8, 13 and 18; the Target-only frames at these positions come from the Target.}
  \label{fig:train-qual-full}
\end{figure}

\begin{figure}[p]
  \centering
  \includegraphics[width=6in]{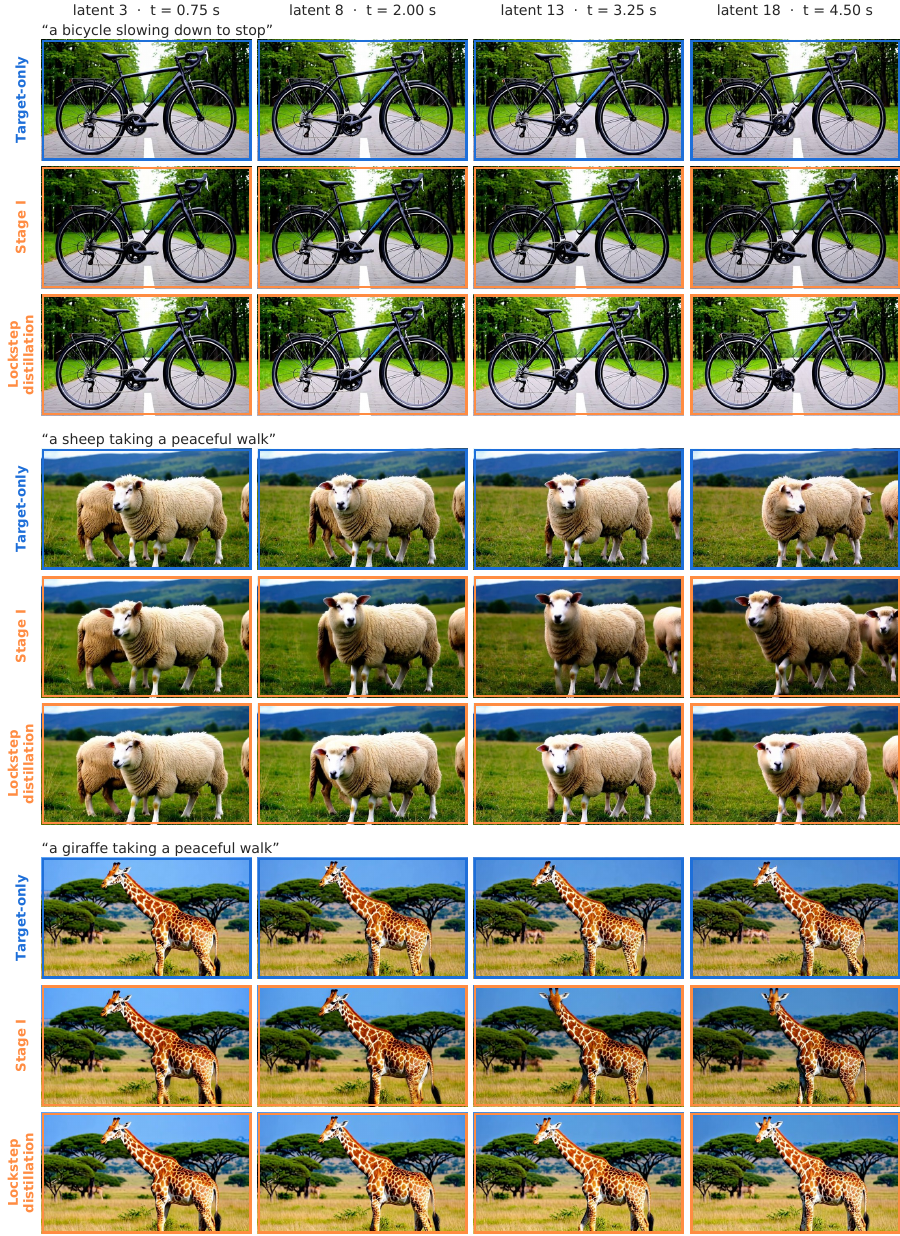}
  \caption{More examples in the setting of \cref{fig:train-qual}: the second to fourth prompts of the evaluation subset, with no selection. The soft drafts of the Stage~I Drafter are clear on the sheep, slight on the bicycle and not visible on the giraffe.}
  \label{fig:tab2-more}
\end{figure}

\Cref{fig:train-qual-full} shows all four drafted positions for the prompt of \cref{fig:train-qual}, and \cref{fig:tab2-more} extends it to the next three prompts of the evaluation subset, without selection. \Cref{tab:single-step} gives the single-step error behind \cref{tab:inputs}: the latent MSE of the clean estimate at five denoising levels (Drafter timesteps 988, 960, 908, 812 and 528). \Cref{fig:context} shows where drafting can start (\cref{sec:ablations}): under teacher forcing with a ground-truth video as the history, the Drafter predicts one latent frame at a time, and the prediction is blurred and doubled at latent 0, which has no earlier frame, but matches the ground-truth frame closely from latent 5 on. The figure does not show latents 1--3; the window size $W=3$ rests on the fixed-route scores of \cref{tab:fixed-routes}.

\begin{table}[H]
  \caption{Single-step latent MSE of the clean estimate for the configurations of \cref{tab:inputs}, from high to low noise.}
  \label{tab:single-step}
  \vskip 0.05in
  \begin{center}
    \begin{small}
        \begin{tabular}{lccccc}
        \toprule
        Configuration & $t=988$ & $t=960$ & $t=908$ & $t=812$ & $t=528$ \\
        \midrule
        A: full history, clean estimate & 0.1141 & 0.0863 & 0.0594 & 0.0388 & 0.0184 \\
        B: no history, clean estimate & 0.1284 & 0.1018 & 0.0764 & 0.0542 & 0.0287 \\
        C: no history, no clean estimate & 0.1530 & 0.1256 & 0.0971 & 0.0697 & 0.0364 \\
        D: full history, no clean estimate & 0.1185 & 0.0887 & 0.0610 & 0.0401 & 0.0192 \\
        E: last 3 frames, no clean estimate & 0.1424 & 0.1100 & 0.0801 & 0.0557 & 0.0284 \\
        F: last 3 frames, clean estimate & 0.1206 & 0.0907 & 0.0634 & 0.0417 & 0.0200 \\
        \bottomrule
      \end{tabular}
    \end{small}
  \end{center}
\end{table}

\section{Timing Protocol}
\label{app:speed}

Each setting is timed with batch size 1 on 20 fixed prompts with 5 repetitions, and Target-only generation on 100 runs. Warm-up runs, which execute the full route, and profiled runs are excluded. The generation loop is the wall time of denoising and commits, including the Drafter, scheduling and feature transfer; the speedup is the mean Target-only time divided by the mean time of the setting. The fixed routes open a fraction of the four groups of three drafted frames at anchors 3, 7, 11 and 15 (\cref{tab:fixed-speed}). Drafter step $s$ runs alongside Target step $s{+}1$.

\begin{table}[H]
  \caption{FLOPs model and measurement on the fixed routes.}
  \label{tab:fixed-speed}
  \vskip 0.05in
  \begin{center}
    \begin{small}
      \begin{tabular}{cccc}
        \toprule
        $\rho$ & Modeled speedup & Measured speedup & Measured / modeled \\
        \midrule
        5.7\% & $1.050\times$ & $1.045\times$ & 99.6\% \\
        17.1\% & $1.165\times$ & $1.164\times$ & 99.9\% \\
        28.6\% & $1.309\times$ & $1.308\times$ & 99.9\% \\
        40.0\% & $1.494\times$ & $1.484\times$ & 99.3\% \\
        51.4\% & $1.740\times$ & $1.732\times$ & 99.6\% \\
        \bottomrule
      \end{tabular}
    \end{small}
  \end{center}
\end{table}

\section{More Qualitative Results}
\label{app:qualitative}

\begin{figure}[p]
  \centering
  \includegraphics[width=\textwidth]{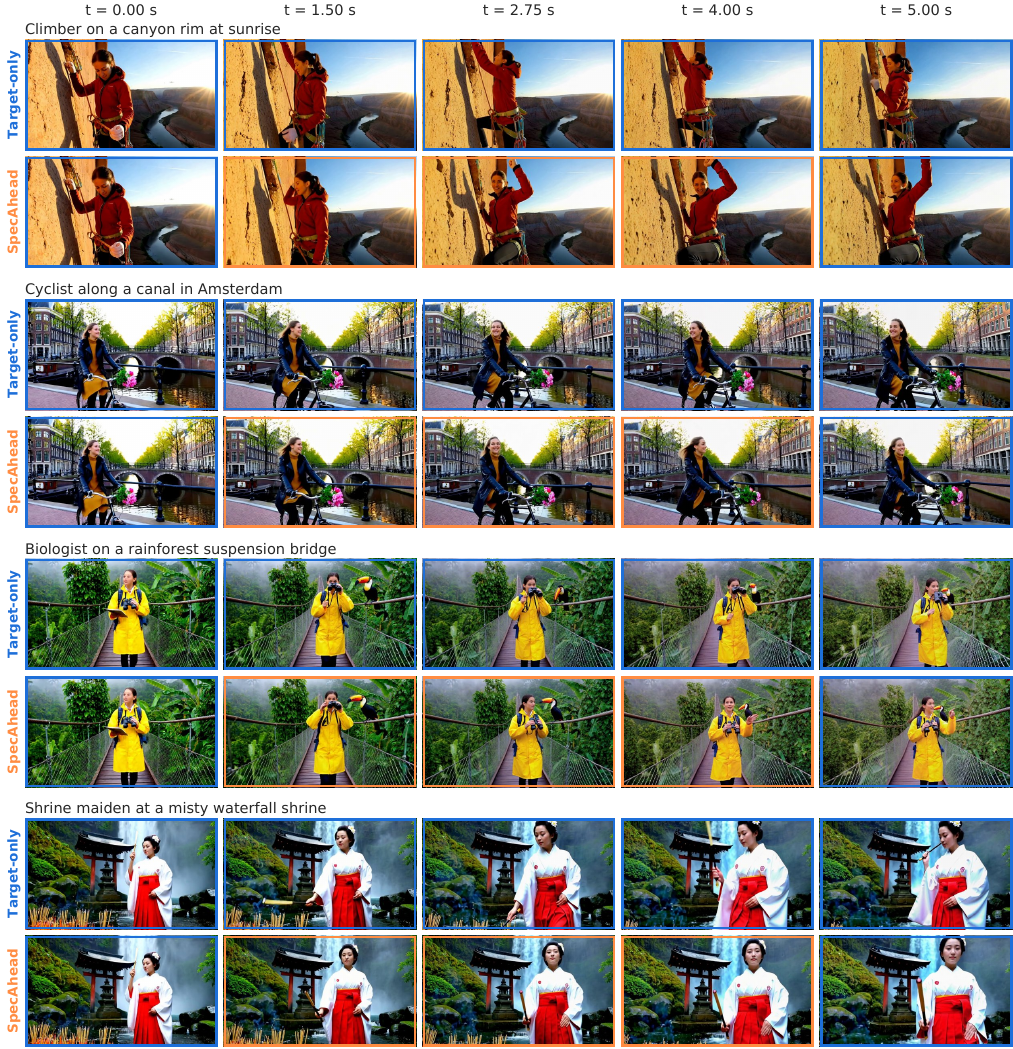}
  \caption{More qualitative comparisons, with the same seed pairing, route and layout as \cref{fig:qualitative}: latent frames 5--7, 10--12 and 15--17 are drafted (orange borders). Titles summarize the prompts; full prompts are listed in \cref{app:qualitative}.}
  \label{fig:qual-more-1}
\end{figure}

\Cref{fig:qual-more-1} shows four more prompts with the route and layout of \cref{fig:qualitative}. The prompts are listed below; prompt 0 is used in \cref{fig:qualitative} and prompts 1--4 in \cref{fig:qual-more-1}.

\begin{small}
\begin{enumerate}
  \setcounter{enumi}{-1}
  \renewcommand{\labelenumi}{\arabic{enumi}.}
  \item Across a snowfield under pink dawn, a skier in a crimson down jacket, fur-lined hood, and mirrored goggles dominates the frame in HDR 4K with sparkling ice detail. First, she plants her poles and adjusts the strap of a small camera on her chest, breath puffing in the cold. Then she pushes off, carves a wide S-curve through powder, and throws a spray of snow toward the lens as the camera follows low and fast, mountains glowing and the sky vast and stunning.
  \item Along a canyon rim at sunrise, a climber in a burnt-orange jacket, chalky hands, and a braided rope coils fills the frame in sharp 4K with warm stone detail. First, she tightens her harness buckle and tests a carabiner, eyes fixed on the route as ravens circle below. Then she steps onto the rock, pulls upward in a steady rhythm, and reaches a ledge to raise one fist, the camera pulling back to reveal a river ribbon and vast, glowing cliffs.
  \item Along a quiet canal in Amsterdam, a cyclist in a mustard sweater, wool coat, and leather gloves dominates the shot in ultra-realistic 4K with crisp brick and water reflections. First, she rings her bell softly and adjusts a bouquet tied to the handlebar, smiling at a passing boat. Then she pedals forward, skirt fluttering, and glances back with a playful grin as the camera follows, revealing bridges, houseboats, and golden evening light. in crisp, lifelike detail. with textures razor sharp.
  \item Along a rainforest suspension bridge, a biologist in a yellow poncho and field vest fills the foreground in HDR 4K with wet leaves and bright insects. First, she checks a notebook, raises binoculars, and freezes as a toucan calls from the canopy. Then she lowers the binoculars, points excitedly, and walks forward carefully while the camera follows, revealing dripping vines, sunlit mist, and a deep green world that feels endless and alive. far from any noise. with the subject filling frame.
  \item At a misty waterfall shrine in Japan, a shrine maiden in a white and vermilion outfit fills the frame in ultra-realistic UHD with drifting incense. First, she lifts a gohei wand and pauses as water roars behind, eyes calm and focused. Then she performs a slow purification gesture and steps toward the torii, the camera rising to reveal mossy stone, maple leaves, and a river of mist that makes the scene feel sacred and stunning. for a beat of silence.
\end{enumerate}
\end{small}

\section{Special Prompt Set}
\label{app:special}

Each pair shares an opening that describes about two seconds of a steady scene; the stable version continues steadily, and the event version introduces an event written as ``Then \dots'', intended for 2--3\,s. The texture controls have complex texture but simple content, and the two hard videos are hard throughout. The ten scenes below are generated with seed 101, and five of them also with seed 202, which gives the 15 pairs; the texture controls and the hard videos use seed 101. \Cref{tab:special} gives $\cmean_v$, $\phi_v$ and the number of drafted frames at each $\lambda$. For the flag pair, $\cmean_v$ is 0.195 versus 0.384 and $\phi_v$ is 0.142 versus 0.293. Texture also raises the drafting error: the library (0.580) and wheat (0.518) controls have $\cmean_v$ above the evaluation-set median of 0.505, although their content is simple. Note that a prompt describes an intended event; the generated video may differ (for example, in the glass event video the water pours onto the table and splashes at the end, but the glass is not knocked over).

\paragraph{Paired probe results.} The event variant has higher drafting error at the first anchor in all 15 pairs, and at 13 to 15 of the 15 anchors in each pair (\cref{fig:difficulty}b). Despite the shared prompt openings, most generated pairs already differ at frame~0. The video-level correlation measures difficulty ranking, not the timing of an event.

\begin{small}
\begin{itemize}
  \item \textbf{glass} (state change, liquid). Opening: ``A clear glass of water stands on a wooden kitchen table beside a sunny window, static close-up camera, soft morning light, photorealistic. At first, the water is perfectly still and light glints on the glass.'' Stable: ``Then nothing changes: the glass stays untouched and the water stays calm while sunlight rests on the table.'' Event: ``Then a hand suddenly knocks the glass over, and water splashes across the table and pours off the edge.''
  \item \textbf{candle} (state change, smoke). Opening: ``A single lit candle stands on a dark wooden table in a quiet room, static close-up camera, warm light, photorealistic. At first, the flame burns steadily and the room is still.'' Stable: ``Then the flame keeps burning calmly with a small, steady glow, and nothing else moves.'' Event: ``Then a gust of wind blows the flame out, and a thick ribbon of white smoke curls and swirls upward.''
  \item \textbf{dog-ball} (motion and interaction). Opening: ``A golden retriever lies on green grass in a sunny park next to a red ball, low static camera, photorealistic. At first, the dog rests calmly and looks around.'' Stable: ``Then the dog keeps lying on the grass, breathing slowly, with only its ears moving slightly.'' Event: ``Then a child runs in and throws the ball, and the dog leaps up, sprints after it and catches it in mid-air.''
  \item \textbf{boxers} (contact). Opening: ``Two boxers in red and blue gloves face each other in a brightly lit boxing ring, static medium shot, photorealistic. At first, they stand apart in their stances, bouncing lightly on their feet.'' Stable: ``Then they keep circling slowly at a distance without touching, watching each other.'' Event: ``Then they rush forward and exchange fast punches, clinch, and push each other against the ropes.''
  \item \textbf{car-turn} (sudden turn). Opening: ``A red sports car drives along a straight desert highway under a clear sky, drone shot following from behind, photorealistic. At first, the car cruises steadily in a straight line.'' Stable: ``Then it keeps cruising straight ahead at the same speed along the empty highway.'' Event: ``Then the car suddenly drifts into a sharp U-turn with tires smoking and speeds back the other way.''
  \item \textbf{pond} (liquid). Opening: ``A calm forest pond at dawn with lily pads and the reflections of tall trees, light mist over the water, static camera, photorealistic. At first, the surface is still like a mirror.'' Stable: ``Then the pond stays quiet, the mist drifts slowly and the reflections stay sharp.'' Event: ``Then a large rock drops into the pond, a tall splash erupts and ripples spread across the whole surface.''
  \item \textbf{flag} (cloth deformation). Opening: ``A white flag hangs from a tall pole on a grassy hilltop under a blue sky, static camera, photorealistic. At first, there is no wind and the flag hangs loosely.'' Stable: ``Then the air stays calm and the flag barely moves.'' Event: ``Then a strong gust hits, and the flag whips and ripples violently in the wind.''
  \item \textbf{balloon} (object state change). Opening: ``A bright red balloon floats in front of a plain white wall, static camera, soft studio light, photorealistic. At first, the balloon hangs still in the air on a thin string.'' Stable: ``Then the balloon keeps floating gently, swaying a little on its string.'' Event: ``Then a needle pops the balloon, and it bursts into shreds of red rubber that scatter through the air.''
  \item \textbf{dominoes} (chain reaction). Opening: ``A long winding line of colorful dominoes stands on a wooden floor, low static camera, warm light, photorealistic. At first, all the dominoes stand perfectly still.'' Stable: ``Then they stay standing in a neat line, catching the light.'' Event: ``Then the first domino tips over and a fast chain reaction knocks the whole line down one after another.''
  \item \textbf{coffee} (liquid, several stages). Opening: ``An empty white ceramic cup sits on its saucer on a caf\'e counter, static close-up camera, warm light, photorealistic. At first, the cup sits still.'' Stable: ``Then the cup stays empty and still while the caf\'e lights glow softly in the background.'' Event: ``Then hot coffee is poured into the cup from above, swirling and splashing as it fills to the brim, with steam rising.''
  \item \textbf{texture-wheat}: ``A vast field of tall golden wheat sways gently in a light breeze, thousands of thin stalks and heads in sharp detail, static wide shot, late afternoon sun, photorealistic.''
  \item \textbf{texture-ocean}: ``A sparkling ocean surface under bright midday sun, countless tiny waves glittering with light, static aerial view, photorealistic.''
  \item \textbf{texture-library}: ``Towering wooden shelves full of colorful old books in a grand library, the camera slowly pans across thousands of book spines, warm light, photorealistic.''
  \item \textbf{hard-kittens}: ``Two fluffy kittens wrestle and tumble over each other on a soft rug, paws swatting and tails flicking the whole time, close-up, photorealistic.''
  \item \textbf{hard-breakdance}: ``A street dancer performs fast breakdance spins and flips on a city sidewalk while a crowd cheers around him, the whole clip full of rapid motion, photorealistic.''
\end{itemize}
\end{small}

\begin{table}[H]
  \caption{Special prompt set: mean predicted difficulty $\cmean_v$ across all candidate indices, measured $\phi_v$ and the number of drafted latent frames (out of at most 12) at each $\lambda$.}
  \label{tab:special}
  \vskip 0.05in
  \begin{center}
    \begin{small}
      \begin{tabular}{lcccccccc}
        \toprule
        Video & Seed & $\cmean_v$ & $\phi_v$ & $\lambda=0.32$ & $0.62$ & $1.09$ & $1.90$ & $3.25$ \\
        \midrule
        balloon-event & 101 & 1.295 & 0.793 & 0 & 0 & 0 & 3 & 12 \\
        balloon-stable & 101 & 0.083 & 0.063 & 12 & 12 & 12 & 12 & 12 \\
        boxers-event & 101 & 1.952 & 1.951 & 0 & 0 & 0 & 0 & 9 \\
        boxers-event & 202 & 2.119 & 1.690 & 0 & 0 & 0 & 0 & 6 \\
        boxers-stable & 101 & 1.393 & 1.391 & 0 & 0 & 0 & 0 & 12 \\
        boxers-stable & 202 & 1.993 & 1.230 & 0 & 0 & 0 & 0 & 9 \\
        candle-event & 101 & 0.115 & 0.091 & 12 & 12 & 12 & 12 & 12 \\
        candle-event & 202 & 0.181 & 0.240 & 10 & 12 & 12 & 12 & 12 \\
        candle-stable & 101 & 0.065 & 0.046 & 12 & 12 & 12 & 12 & 12 \\
        candle-stable & 202 & 0.074 & 0.047 & 12 & 12 & 12 & 12 & 12 \\
        car-turn-event & 101 & 0.630 & 0.810 & 0 & 0 & 10 & 12 & 12 \\
        car-turn-event & 202 & 0.846 & 0.447 & 0 & 0 & 0 & 12 & 12 \\
        car-turn-stable & 101 & 0.424 & 0.337 & 0 & 0 & 12 & 12 & 12 \\
        car-turn-stable & 202 & 0.313 & 0.290 & 0 & 12 & 12 & 12 & 12 \\
        coffee-event & 101 & 0.209 & 0.322 & 6 & 12 & 12 & 12 & 12 \\
        coffee-stable & 101 & 0.093 & 0.088 & 12 & 12 & 12 & 12 & 12 \\
        dog-ball-event & 101 & 1.905 & 1.196 & 0 & 0 & 0 & 0 & 9 \\
        dog-ball-event & 202 & 1.832 & 1.092 & 0 & 0 & 0 & 0 & 11 \\
        dog-ball-stable & 101 & 0.272 & 0.341 & 0 & 12 & 12 & 12 & 12 \\
        dog-ball-stable & 202 & 0.377 & 0.450 & 0 & 9 & 12 & 12 & 12 \\
        dominoes-event & 101 & 0.825 & 1.110 & 0 & 0 & 0 & 12 & 12 \\
        dominoes-stable & 101 & 0.163 & 0.056 & 12 & 12 & 12 & 12 & 12 \\
        flag-event & 101 & 0.384 & 0.293 & 0 & 9 & 12 & 12 & 12 \\
        flag-stable & 101 & 0.195 & 0.142 & 9 & 12 & 12 & 12 & 12 \\
        glass-event & 101 & 0.634 & 0.479 & 0 & 0 & 9 & 12 & 12 \\
        glass-event & 202 & 0.688 & 0.915 & 0 & 0 & 9 & 12 & 12 \\
        glass-stable & 101 & 0.067 & 0.073 & 12 & 12 & 12 & 12 & 12 \\
        glass-stable & 202 & 0.074 & 0.069 & 12 & 12 & 12 & 12 & 12 \\
        hard-breakdance & 101 & 3.675 & 3.032 & 0 & 0 & 0 & 0 & 0 \\
        hard-kittens & 101 & 1.748 & 2.743 & 0 & 0 & 0 & 0 & 12 \\
        pond-event & 101 & 0.272 & 0.454 & 0 & 12 & 12 & 12 & 12 \\
        pond-stable & 101 & 0.209 & 0.170 & 6 & 12 & 12 & 12 & 12 \\
        texture-library & 101 & 0.580 & 0.637 & 0 & 0 & 12 & 12 & 12 \\
        texture-ocean & 101 & 0.164 & 0.283 & 12 & 12 & 12 & 12 & 12 \\
        texture-wheat & 101 & 0.518 & 0.567 & 0 & 0 & 12 & 12 & 12 \\
        \bottomrule
      \end{tabular}
    \end{small}
  \end{center}
\end{table}

\section{Extended Related Work}
\label{app:related}

\paragraph{Long videos and memory.} Rolling Forcing, LongLive and LongLive-2.0 extend autoregressive video diffusion to minutes \citep{rollingforcing,longlive,longlive2}; LongLive-2.0 also adds low-precision inference and asynchronous VAE decoding. MemFlow retrieves the history frames most relevant to the prompt of each chunk \citep{memflow}, LongLive-RAG treats past latents as searchable memory \citep{longliverag}, Ring Forcing trains retrieval from distant history for long-term memory \citep{ringforcing}, Echo-Infinity learns memory queries that absorb frames leaving the local window \citep{echoinfinity}, and Resampling Forcing trains autoregressive video diffusion by self-resampling history frames \citep{resamplingforcing}.

\paragraph{Distillation and alignment.} Context-Matched Distillation scores each target with a causal teacher under the student's own prefix \citep{contextmatched}; Mask Forcing counters mode collapse in autoregressive DMD by replacing parts of the noisy self-rollout inputs with cleaner tokens \citep{maskforcing}; Reward Forcing biases distribution matching toward more dynamic samples \citep{rewardforcing}; AR-CoPO aligns streaming generators with contrastive policy optimization \citep{arcopo}.

\paragraph{Large--small collaboration and future prediction.} SRDiffusion runs the large model on high-noise steps and a small model on low-noise steps \citep{srdiffusion}, and TRACK switches to the small model at the denoising steps where an offline calibration finds the two models in agreement \citep{track}. BigSmall lets the 14B model generate the opening chunk and sketch the first denoising step of chunks where the content changes, and the 1.3B model renders the rest \citep{bigsmall}. SDVG drafts each block with a 1.3B model, decodes it, scores it with ImageReward and regenerates low-scoring blocks with the 14B model \citep{sdvg}. Next Forcing's multi-chunk prediction modules supervise the main model at several temporal scales and can also speed up inference \citep{nextforcing}, and Prospective Forcing reports that its offset prediction heads improve long-horizon quality even when they are removed at inference \citep{prospectiveforcing}.

\paragraph{Serving under changing conditions.} Speculative sampling in interactive video generation pads each call with extra noisy latents and serves their predictions while the condition stays the same \citep{specsamplingvideo}. Like SpecAhead, it relies on conditions that are fixed for a stretch of frames.

\end{document}